\documentclass[letterpaper]{article}
\usepackage[preprint]{aaai2027}
\usepackage[hyphens]{url}
\usepackage{graphicx}
\usepackage{natbib}
\usepackage{caption}
\usepackage{amsmath,amssymb,amsthm}
\usepackage{tikz}
\usepackage{flafter}
\newtheorem{theorem}{Theorem}
\newtheorem{proposition}{Proposition}
\newif\ifsequential
\ifdefined\WithoutSequential\sequentialfalse\else\sequentialtrue\fi

\newcommand{\Q}{\mathbb{Q}}
\newcommand{\eps}{\varepsilon}
\definecolor{curve}{RGB}{28,77,110}
\definecolor{contact}{RGB}{155,59,25}
\title{Which Answers Must Be Kept Exactly?}
\author{Ruize Sun\textsuperscript{1}, Fengshuo Liu\textsuperscript{2}, Ying LIU\textsuperscript{3}}
\affiliations{\textsuperscript{1}Korea University \quad \textsuperscript{2}Imperial College London \quad \textsuperscript{3}The Hong Kong Polytechnic University\\2025150487@korea.ac.kr, fengshuo.liu26@imperial.ac.uk, yarden.liu@connect.polyu.hk}
\begin{document}
\maketitle
\begin{abstract}
Can a decision rule need an exact answer even when it can report arbitrarily many decimal places? A dense set of centers preserves the infimum of the covering radius. Fix the tolerance instead: in an identifiable Gaussian model one irrational report separates the reference from wrong states by divergence \(0.485\) (rounded), versus at most \(0.315\) for rational reports.
\ifsequential
Omitting it requires asymptotically at least \(53\%\) more samples at the reference for the same uniform error guarantee.
\else
With a different sensor, omitting it caps reporting at the reference at \(10\%\) under a uniform \(5\%\) error budget; retaining it permits \(95\%\) with two observations.
\fi
On a tenths display the information loss exceeds \(31\%\) even under simultaneous perturbations of target, sensor and tolerance. For a known sensor we identify the exact report to retain, if any. For a fixed target, reference and tolerance, a finite list works for all polynomial calibrations. Cubic sensors already make each entry necessary.
\end{abstract}

\section{What Should the Receiver Be Able to Read?}
Suppose two possible states require reports within one unit of \(b-1\) and \(b+1\), respectively, where \(b\) is irrational. Their acceptance intervals are \([b-2,b]\) and \([b,b+2]\). Their only common answer is \(b\). No number of decimal places suffices. Yet with any extra tolerance \(\rho>0\), a sufficiently fine decimal fits in \([b-\rho,b+\rho]\).

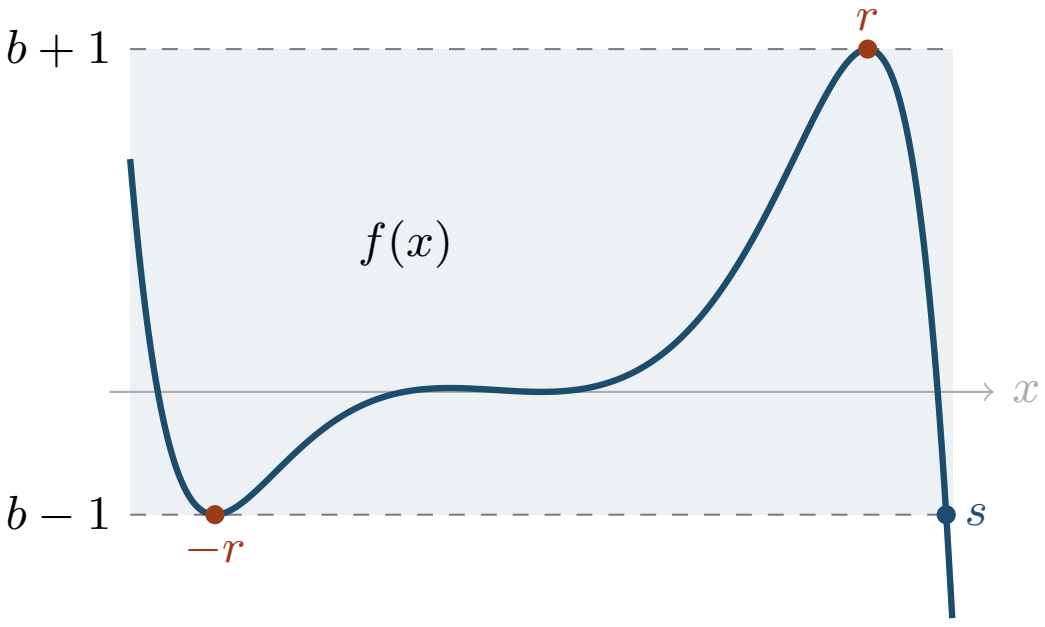
\begin{figure}[t]
\centering
\begin{tikzpicture}[x=2.72cm,y=1.54cm,font=\small]
\def\bb{0.47247039}
\fill[curve!8] (-1,{\bb-1}) rectangle (1,{\bb+1});
\draw[gray,dashed] (-1,{\bb-1}) -- (1,{\bb-1});
\draw[gray,dashed] (-1,{\bb+1}) -- (1,{\bb+1});
\draw[gray!65,->] (-1.05,0) -- (1.1,0) node[right] {\(x\)};
\draw[curve,very thick,samples=160,domain=-1:1,smooth,variable=\x]
plot ({\x},{\x*\x*(1-(\x)^6)+(\x)^3*(3-4*(\x)^6)});
\fill[contact] (-.7937,{\bb-1}) circle (1.8pt) node[below] {\(-r\)};
\fill[contact] (.7937,{\bb+1}) circle (1.8pt) node[above] {\(r\)};
\fill[curve] (.98455,{\bb-1}) circle (1.8pt) node[right] {\(s\)};
\node[left] at (-1,{\bb+1}) {\(b+1\)};
\node[left] at (-1,{\bb-1}) {\(b-1\)};
\node[above] at (-.33,.45) {\(f(x)\)};
\end{tikzpicture}
\caption{The target touches the band centered at \(b\) twice before leaving it. With \(Y\sim N(x,1)\) and reference zero, the first strictly wrong states for \(b\) lie just beyond \(s\). Lowering the band excludes \(r\); raising it excludes \(-r\). The two distances from zero, \(r\) and \(s\), give the two information values \(r^2/2\) and \(s^2/2\).}
\label{fig:band}
\end{figure}

A designer has two choices: add decimal places, or reserve one symbol. In Figure~\ref{fig:band}, the receiver can decode \texttt{B} as the unique real root of \(256b^3=27\). Both parties use that exact value in the tolerance test. Decoding \texttt{B} as \(0.472\), for example, would already lose the upper contact.

To see what one answer is worth, observe \(Y\sim N(x,1)\) and take zero as the reference state. Score each report by the least divergence \(x^2/2\) among states where it would be wrong. Let \(W_m(\rho)\) be the best score with \(m\) decimal places (grid \(10^{-m}\mathbb Z\)) and tolerance \(1+\rho\). For this target,
\begin{align*}
 \lim_{m\to\infty}\lim_{\rho\downarrow0}W_m(\rho)&\simeq0.315 &&\text{(tighten first)},\\
 \lim_{\rho\downarrow0}\lim_{m\to\infty}W_m(\rho)&\simeq0.485 &&\text{(refine first)}.
\end{align*}
Rounding \(b\) exposes a contact. In the usual covering-radius problem, arbitrarily fine decimals approximate the best radius. Here any positive slack opens the intersection, but at the specified tolerance no decimal enters it. A fixed grid leaves a more robust effect: on a tenths display the information loss still exceeds \(31\%\) when the target, calibration and tolerance all vary.

\citet[full version, Appendix~F.1]{poiani} show that a finite net can miss the best answer and warn that a grid can discard every locally identifiable answer. In their Gaussian example, finer nets recover the interior value. In ours, the full set of rational reports loses value even though direct observations distinguish all states. The answer-wise divergence optimization follows \citet[Theorem~1]{dk} for finite answer sets. Here the restriction can be dense and nonclosed.

\paragraph{What is the information value?}
At state \(x\in I=[-1,1]\) we observe \(N(g(x),1)\). A report \(a\) is correct when \(|f(x)-a|\le\eps\). Fix a reference state \(u\). Its acceptable reports form \(A=[f(u)-\eps,f(u)+\eps]\). A rival is any state at which \(a\) is strictly wrong. Its per-observation Kullback--Leibler divergence from the reference is \(p(x)=(g(x)-g(u))^2/2\). For available reports \(S\subseteq A\), define
\[
 J(a)=\inf_{|f(x)-a|>\eps}p(x),\qquad
 V(S)=\sup_{a\in S}J(a).
\]
A higher score means that every strictly wrong rival is better separated from the reference. The observation laws are fixed. A different report can have different rivals. An everywhere-correct report scores \(+\infty\). We compare all acceptable real reports with \(D=A\cap\Q\), which even allows exact fractions.

\section{Which Symbols Should a Format Reserve?}
Assume \(f\) is a nonconstant polynomial with rational coefficients, \(u\in I\cap\Q\), \(\eps\in\Q\) is positive, and \(p\) is continuous and nonnegative with \(p(u)=0\). The Gaussian model is one such cost.

Which reports could play the role of \(b\)? Form a list \(P\) from the target. For each local maximum value \(h\), look for a local minimum value \(\ell=h-2\eps\). Include their midpoint \(a=h-\eps\) if it is irrational and belongs to \(A\). Count one-sided extrema at the endpoints. A degree-\(d\) target has at most \(d+1\) locations to inspect. For each listed \(a\), find the least cost on each band edge and keep the larger of the two:
\[
 c_\pm(a)=\min_{f(x)=a\pm\eps}p(x),\quad
 R(a)=\max\{c_+(a),c_-(a)\}.
\]
Each minimum includes crossings as well as touches. Moving the report down exposes the upper edge. Moving it up exposes the lower. The better direction explains the maximum in \(R\).

The proof uses the standard nested-interval construction from scalar optimal recovery \citep{micchelli,devore}. Collect all rivals of cost at most \(t\) in \(K_t=\{x:p(x)\le t\}\), including \(u\). If their extreme target values are \(h_t,\ell_t\), the reports correct on all of them form
\[
 B_t=[h_t-\eps,\ell_t+\eps]\subseteq A.
\]
Reversed endpoints mean that the interval is empty. The span \(\omega_u(t)=h_t-\ell_t\), anchored at \(u\), is nondecreasing and right-continuous because \(K_{t_n}\downarrow K_t\) when \(t_n\downarrow t\). The full value is its generalized inverse \(\sup\{t\ge0:\omega_u(t)\le2\eps\}\), taking zero for an empty feasible set. The relevant question is how long the span can stay at exactly \(2\eps\).

\begin{theorem}[Fixed-sensor criterion]\label{thm:fixed}
\(V(D)<V(A)\) if and only if some \(a\in P\) satisfies \(R(a)<J(a)\). When the strict inequality holds, the passing candidate is unique. Keeping it gives \(V(A)=J(a)\). Omitting it leaves
\[
             V(D)=V(A\setminus\{a\})=R(a).
\]
\end{theorem}

For a designer starting with rational reports, the decision is binary. If a candidate passes, add a symbol decoding to it. The gain is exactly \(J(a)-R(a)\). If none passes, the rational format already has the full supremum. The test uses the specified target, reference and sensor before any observation is taken.

\begin{proof}
Every report in \(B_t\) scores at least \(t\), and every report outside it scores at most \(t\).
Suppose \(V(D)<V(A)\). Choose \(a\) scoring above \(V(D)\) and any finite \(V(D)<t<J(a)\). Then \(a\in B_t\) and \(B_t\) contains no rational report. The only possibility is \(B_t=\{a\}\). Thus two states of cost at most \(t\) have targets \(a+\eps\) and \(a-\eps\). Each has a relative neighborhood of cost below \(J(a)\), throughout which \(a\) is correct. The upper contact is therefore a local maximum and the lower a local minimum. This proves \(a\in P\). Taking \(t\) down to \(V(D)\) gives \(R(a)\le V(D)<J(a)\).

Conversely, suppose \(R(a)<J(a)\). Every report below \(a\) fails at the cheapest upper contact, and every report above \(a\) fails at the cheapest lower contact. Hence all other scores are at most \(R(a)\). For any \(0\le t<R(a)\), at least one edge is absent from \(K_t\), and the band centered at \(a\) covers \(K_t\). The missing edge leaves room to move the report in at least one direction, so \(B_t\) has positive length. Some rational report in it scores at least \(t\). Hence \(V(D)=R(a)\), also when \(R(a)=0\) by nonnegativity. Only \(a\) can exceed this value.
\end{proof}

For a fixed set of states, the least covering radius is half the target span, attained at its midpoint \citep[Eq.~(2.11)]{devore}. The radius as a function of the center is 1-Lipschitz, so restricting the center to a dense set preserves its infimum \citep[see also][]{donoho,paruchuri}. Fix the radius instead. A strict loss occurs exactly when \(\omega_u\) has a positive-length plateau at height \(2\eps\) with an irrational midpoint. On its interior \(R(a)<t<J(a)\), the nested intervals all equal \(\{a\}\). The endpoints give the two information values. Even in the full format, the uniform alternative-set approximation of \citet[Assumption~3]{poiani} fails at the contact: a small ball about a nearby rational report can contain \(b\). Ruling out the whole ball then costs at least \(J(b)\), while ruling out its center costs at most \(R(b)<J(b)\).

\paragraph{If the sensor is chosen later.}
A designer who must choose the output format before learning the calibration has a different quantifier: the format must work for every sensor.
\begin{theorem}[Sharp degree for strong separation]\label{thm:cubic}
\(P\) is the smallest set to adjoin to the rationals that preserves the full value for every Gaussian mean polynomial with rational coefficients. For every \(a\in P\) and \(0<\eta<1\), a rational cubic mean achieves
\[
       J(a)\ge1,\qquad \sup_{z\in A\setminus\{a\}}J(z)\le\eta .
\]
If \(a\) has a strictly wrong state, no sequence of means of degree at most two can achieve these bounds as \(\eta\downarrow0\).
\end{theorem}

The cubic places three near-zeros at the reference and the two contacts. A quadratic is controlled everywhere by its values at those three points (Appendix B). The degree threshold concerns arbitrarily strong separation. As the next example shows, a linear sensor already suffices for strict loss.

\section{One Target, Two Calibration Decisions}
Take \(u=0,\ \eps=1\) and
\[
 f(x)=x^2(1-x^6)+x^3(3-4x^6).
\]
Write \(r=2^{-1/3}\), \(b=3r^2/4\). The derivative \(f'(x)=(2+9x)x(1-4x^6)\) makes the geometry in Figure~\ref{fig:band} explicit. At \(-r\) the target has a local minimum \(b-1\); at \(r\) it has a local maximum \(b+1\). The other stationary and endpoint values are rational: \(f(0)=0\), \(0<f(-2/9)<1\), \(f(-1)=1\), and \(f(1)=-1\). Thus \(P=\{b\}\). On \((r,1)\) the target decreases strictly and crosses \(b-1\) at a unique \(s\). Substitution brackets \(s\) between \(0.984\) and \(0.985\). The monotone pieces then give the full upper-edge set \(\{r\}\), lower-edge set \(\{-r,s\}\), and strictly wrong set \((s,1]\).

\paragraph{Direct observations.}
For \(g(x)=x\), cost increases with distance from zero. The upper and lower edges both have cheapest cost \(r^2/2\), whereas \(J(b)=s^2/2\). Theorem~\ref{thm:fixed} gives the exact values
\[
       V(D)=r^2/2 \simeq 0.315,\qquad
       V(A)=s^2/2 \simeq 0.485 .
\]
Between the contact cost \(r^2/2\) and the crossing cost \(s^2/2\), only \(b\) covers all cheap states. This is the gap in the opening limits.

\paragraph{Changing the calibration.}
Use instead the strictly increasing mean \(g(x)=x-x^2/2\). Now \(|g(-r)|>1\) and \(0<g(r)<g(s)<1/2\). The cheapest lower-edge state is \(s\), approached by strictly wrong states. Hence \(c_-(b)=J(b)\) and the strict test fails. Both sensors distinguish every pair of states, yet only the direct sensor needs the symbol.

\paragraph{If the receiver accepts only tenths.}
How much slack would make a decimal an adequate substitute? Take the original target and a closed display set \(G\) missing \(b\). With slack \(\rho\), the reports that cover both contacts form exactly \([b-\rho,b+\rho]\). For \(\rho<d=\min_{q\in G}|q-b|\), every displayed report still scores at most \(r^2/2\). At \(d\), a nearest value covers the entire old band and scores at least \(s^2/2\).
For tenths, \(d=0.5-b\simeq0.02753\). Suppose the target changes by at most \(0.005\) uniformly and the tolerance is anywhere in \([1.01,1.02]\). The center \(b\) still covers \([-s,s]\). Each tenth still fails at \(r\) or \(-r\): its error there is at least \(1+d-0.005>1.02\). Even if the sensor also changes, with \(|g(x)-g(0)-x|\le0.01\) throughout, the relative information loss exceeds
\[
  1-\left(\frac{0.794+0.01}{0.984-0.01}\right)^2 > 31\% ,
\]
since \(r<0.794\) and \(s>0.984\). This is a loss relative to the best real report for the \emph{same perturbed problem}. Losing value over all rationals requires exact contact. On a fixed grid, the distance to the nearest grid point gives both contacts room to move.

\section{What Does the Format Cost After Sampling?}
\ifsequential
Give a rule independent observations \(Y_i\sim N(g(x),1)\). At a stopping time \(\tau_\delta\) it issues one report. It may keep sampling forever. At every state we require the probability of ever issuing a wrong report to be at most \(\delta\). We measure expected sample size at the reference \(u\), counting nontermination as infinite time.

\begin{proposition}[Cost of an omitted report]\label{prop:cost}
Suppose \(R(a)<J(a)\). Write \(L_\delta=\log(1/\delta)\). If \(R(a)>0\), every family of rules omitting \(a\) satisfies
\[
 \liminf_{\delta\downarrow0}\frac{\mathbb E_u\tau_\delta}{L_\delta}
 \ge \frac1{R(a)} .
\]
If \(R(a)=0\), its probability of ever reporting at \(u\) is at most \(2\delta\). With \(a\) available, a rule satisfying the same error constraint achieves
\[
 \limsup_{\delta\downarrow0}\frac{\mathbb E_u\tau_\delta}{L_\delta}
 \le \frac1{J(a)} .
\]
\end{proposition}

\paragraph{Two distinguishable contacts.}
In the direct example, omitting \(b\) costs at least \(2/r^2\) samples per unit of \(\log(1/\delta)\); keeping it costs at most \(2/s^2\). The ratio is \(s^2/r^2>1.53\). Thus even a format allowing every real number except \(b\) needs asymptotically at least \(53\%\) more samples at zero than an attainable rule with \(b\). Appendix D proves the bounds by splitting reports at the midpoint and certifying a report with a Gaussian confidence interval. In this direct example certification can also ensure almost sure termination at every state.

\paragraph{Two indistinguishable contacts.}
What becomes of the sample penalty when both contacts share the reference law? Now fix a sample size and allow abstention. Reporting at the reference has an absolute ceiling.
\else
Give the rule \(n\) independent observations and allow it to abstain. How often can it report at zero if its probability of issuing a wrong report is bounded at every state?
\fi
Choose \(g(x)=x(1-4x^6)\) in Figure~\ref{fig:band}. The contacts \(\pm r\) and the reference now have identical laws. Write \(\delta\le 1/2\) for that unconditional error bound. Reports below \(b\) are wrong at \(r\); reports above it are wrong at \(-r\). Each event has probability at most \(\delta\) at zero. Omitting \(b\) thus bounds the reporting probability at the reference by \(2\delta\) for every sample size. To attain the cap, issue \(0\) and \(1\) with probability \(\delta\) each, otherwise abstain. Their bands \([-1,1]\) and \([0,2]\) together cover the target range, so at most one choice is wrong at any state.

With \texttt{B} available, take two observations. Issue \texttt{B} when \(|\sqrt{2}\,\bar Y|\le2\), and otherwise abstain. At zero, \(\sqrt{2}\,\bar Y\) is standard normal, so the reporting probability is \(2\Phi(2)-1>0.95\). A wrong state for \texttt{B} has \(x>s>0.984\). There \(|g(x)|=x(4x^6-1)\) increases with \(x\), so the standardized mean has magnitude greater than \(3.66\). Entering the reporting interval from either side requires a normal fluctuation of at least \(1.66\) toward zero. The probability of a wrong report is thus at most \(\Phi(-1.66)<0.05\) at every state. Here \(\Phi\) is the standard normal distribution function.

The two contacts explain both outcomes. Under direct observation, distinguishing them takes samples. Under this calibration, no sample can distinguish them. Reserving their shared report lets the rule act without deciding which contact generated the data.

\section*{AI Use Statement}
The first author chose the problem, set the scope of the claims, decided which results to keep and how to present them, and takes responsibility for the manuscript. OpenAI Codex was used as a research and writing assistant in working out the examples and proofs, comparing the results with the literature, and drafting and polishing the text and figure. Model-based reviews suggested the degree lower bound and the sharp reporting probability, and helped locate the scalar recovery comparison.

\bibliography{references}
\appendix
\section{Appendix A. The Two Limits}
Let \(U(e)\) be the real-report value at tolerance \(e\). For two states write \(\Delta=f(x)-f(y)\) and \(w=\max(p(x),p(y))\). An acceptable center for all of \(K_t\) exists precisely when its target span is at most \(2e\). Hence
\[
 U(e)=\inf_{\Delta>2e}w,\qquad
 U(e-)=\min_{\Delta\ge2e}w ,
\]
where \(U(e-)\) is the left limit and an empty minimum is infinite. Compactness gives the second formula by taking limits of state pairs. The first is the pairwise form of the generalized inverse of \(\omega_u\). It gives right continuity: each pair with \(\Delta>2e\) still qualifies at some larger tolerance.

Suppose \(L=U(e-)<U(e)\). A pair of cost \(L\) spans exactly \(2e\). For \(L\le t<U(e)\) this pair spans the full range on \(K_t\), so its midpoint \(b\) alone covers \(K_t\). If \(b\) is irrational, the rational value is \(L\): below \(L\) the feasible interval has positive length and contains a decimal; above \(L\) every other report fails at one contact.

For the exceptional report, Theorem~\ref{thm:fixed} thus identifies both levels: \(L=R(b)\) and \(U(e)=J(b)\). At each fixed precision the nearest decimal to \(b\) has positive distance. Below that much slack every displayed value misses a contact and scores at most \(L\). For each \(t<L\), some finite decimal covers \(K_t\) even at zero slack, giving the matching lower limit. In the reverse order, fix \(\rho>0\). A sufficiently fine decimal lies within \(\rho\) of \(b\) and covers its whole original band. The refined value is between \(U(e)\) and \(U(e+\rho)\); right continuity gives the second limit. Both inner limits exist by monotonicity. In Figure~\ref{fig:band}, these levels are the contact cost \(r^2/2\) and the crossing cost \(s^2/2\).

\section{Appendix B. A Format for Unknown Sensors}
\begin{proof}[Proof of Theorem~\ref{thm:cubic}]
Choose a local maximum \(v\) at the upper edge of \(a\)'s band and a local minimum \(w\) at its lower edge. Near each of \(v,w\) the report is valid. It is also strictly valid at \(u\) since \(a\) is irrational and \(A\) has rational endpoints. The closure \(F\) of the strictly wrong states misses all three points. The cubic \((x-u)(x-v)(x-w)\) can therefore be scaled by a positive integer to have magnitude greater than two on \(F\). If \(F\) is empty this condition is vacuous. Replace \(v,w\) in the factors by nearby rationals. By uniform convergence the resulting rational cubic \(g\) can satisfy both \(|g|>\sqrt{2}\) on \(F\) and \(|g(v)|,|g(w)|<\sqrt{2\eta}\), with \(g(u)=0\). This gives the two asserted bounds, since any other report fails at \(v\) or \(w\). Omitting \(a\) can therefore cost value even if all other real reports are allowed. Keeping \(P\) suffices by Theorem~\ref{thm:fixed}.

For the lower bound, suppose a mean of degree at most two gives the displayed separation. Theorem~\ref{thm:fixed} implies that \(a\) is the unique exceptional report and \(R(a)\le\eta\). Pick a cheapest root on each edge, now denoted \(v,w\). The polynomial \(h=g-g(u)\) vanishes at \(u\) and has magnitude at most \(\sqrt{2\eta}\) at \(v,w\). Interpolation at the three distinct nodes yields
\[
 \|h\|_{\infty,I}\le
 \bigl(\|L_v\|_{\infty,I}+\|L_w\|_{\infty,I}\bigr)\sqrt{2\eta},
\]
where \(L_v,L_w\) are the Lagrange basis polynomials for these nodes. Both edge root sets are finite and exclude \(u\), so a finite constant \(C\) bounds the parenthesis for every choice of cheapest roots. At any strictly wrong state the divergence is at most \(C^2\eta\). This contradicts \(J(a)\ge1\) for sufficiently small \(\eta\).
\end{proof}

The degree threshold concerns arbitrarily strong separation with unrestricted coefficients and a fixed target, tolerance and omitted report. The direct-observation example gives a strict loss with a linear mean.

\section{Appendix C. A Family with Exact Contact}
For a paired maximum \(h\) and minimum \(\ell\), the prescribed gap must equal \(2\eps\) and the sum \(h+\ell\) must be irrational. In Figure~\ref{fig:band}, the odd part takes the rational values \(\pm1\) at the contacts while the even part takes the same irrational value \(b\). Return to direct observations \(g(x)=x\). Write the target as its even and odd parts \(E+O\) and replace it by \(aE+O\), for any rational \(0<a\le1\), at tolerance one. At \(\pm r\) the new values are \(ab\pm1\). Their only common report \(ab\) is irrational, so rational reports still score at most \(r^2/2\). On \([-s,s]\), the centered target is
\[
     a(f-b)+(1-a)O .
\]
Both terms being averaged lie in \([-1,1]\): the original band covers this interval of states, and \(O=3y-4y^3\) with \(y=x^3\in[-1,1]\). Hence \(ab\) still scores at least \(s^2/2\). This family preserves the edge separation by construction. Under unrestricted rescaling \(\lambda f\), only finitely many positive scales can keep any extremal gap equal to two.

\ifsequential
\section{Appendix D. From Information to Sample Size}
\paragraph{Lower bound.}
We use a fixed-confidence change of measure as in \citet{gk} and \citet{dk}. In the direct example the two signs of the report minus the midpoint and the three states \(0,\pm r\) already form a finite multiple-answer lower-bound problem. We give the Gaussian argument so that the conclusion also covers coincident observation laws and arbitrary output sets. Fix \(0<\eta<1/2\) and abbreviate \(L=\log(1/\delta)\). For \(R=R(a)>0\), use a common horizon \(N=\lfloor(1-2\eta)L/R\rfloor\). For reports below \(a\) choose a cheapest upper-edge state \(v\), where every such report is wrong; for reports above \(a\) choose a cheapest lower-edge state. Write \(E\) for either event of stopping on the indicated side and \(v\) for its witness. Then \(\mathbb P_v(E)\le\delta\) and \(c=p(v)\le R\).

Under \(u\), let \(S_n=\sum_{i\le n}(Y_i-g(u))\) and \(d=g(v)-g(u)\). The log likelihood ratio for \(v\) against \(u\) at time \(n\) is \(Z_n=dS_n-nc\). On \(E\cap\{\tau_\delta\le N\}\), summing the finite-time likelihood identities over stopping times gives
\[
 \mathbb P_u(E,\ \tau_\delta\le N,\ Z_{\tau_\delta}\ge-(1-\eta)L)
 \le e^{(1-\eta)L}\mathbb P_v(E)\le\delta^\eta .
\]
If \(Z_n<-(1-\eta)L\) before or at \(N\), then \(dS_n<-\eta L\). For \(c>0\), the exponential martingale maximal bound gives
\[
 \mathbb P_u\!\left(\min_{n\le N}dS_n<-\eta L\right)
 \le e^{-\eta^2L^2/(4cN)}.
\]
Here \(d^2=2c\), and \(cN\le(1-2\eta)L\), so the bound vanishes as \(\delta\downarrow0\). If \(c=0\) the laws coincide and \(\mathbb P_u(E)\le\delta\) directly. The two events exhaust all finite stops when \(a\) is omitted. Thus \(\mathbb P_u(\tau_\delta\le N)=o(1)\) for fixed \(\eta\). Use \(\mathbb E_u\tau_\delta\ge N\mathbb P_u(\tau_\delta>N)\), take \(\delta\downarrow0\), then \(\eta\downarrow0\). If \(R=0\), both witnesses have cost zero, so summing their two error bounds gives \(2\delta\).

\paragraph{Attainability.}
For a fixed output \(a\), use the confidence radius and compatible states
\[
 \begin{aligned}
 c_n&=\sqrt{2\log(2n(n+1)/\delta)/n},\\
 C_n&=\{x\in I:|g(x)-\bar Y_n|\le c_n\}.
 \end{aligned}
\]
Stop and issue \(a\) as soon as it is correct throughout \(C_n\). At any true state the chance of exclusion at time \(n\) is at most \(\delta/[n(n+1)]\), so the chance of ever issuing a wrong report is at most \(\delta\). An everywhere-correct report can be issued immediately, giving coefficient zero if \(J(a)=\infty\).

Otherwise write \(h=\sqrt{2J(a)}>0\). Each strictly wrong mean is at least \(h\) from \(g(u)\). Fix \(0<t<h/2\) and take \(n_0=\lceil2L/(h-2t)^2\rceil\). For all sufficiently small \(\delta\), \(c_n\le h-t\) for every \(n\ge n_0\): \(c_{n_0}\to h-2t\), and \(c_n\) is eventually decreasing uniformly for \(\delta\le1/2\). If \(|\bar Y_n-g(u)|<t\) at such an \(n\), then \(C_n\) contains no wrong state. Hence
\[
 \mathbb E_u\tau_\delta\le n_0+\sum_{n\ge n_0}2e^{-nt^2/2}.
\]
Divide by \(L\), take \(\delta\downarrow0\) and then \(t\downarrow0\) to obtain \(2/h^2=1/J(a)\).

\paragraph{Termination in the direct example.}
To stop beyond the reference as well, enumerate the rational reports on the real line. At time \(n\), test \(b\) and the first \(n\) rationals, issuing the first report correct on all of \(C_n\). The same simultaneous coverage controls errors for every choice, and testing \(b\) preserves the upper bound at zero. When \(g(x)=x\), the sample mean converges to the true \(x\) almost surely and \(c_n\to0\). Some rational lies strictly within tolerance of \(f(x)\); by continuity it is correct on a neighborhood of \(x\). Eventually this rational is tested and all of \(C_n\) lies in that neighborhood. This argument requires no termination assumption for other sensors.
\fi
\end{document}